# GDGFE: Joint Spatial–Channel Feature Enhancement for Point Clouds via Geometry-Guided Cross-Group Interaction

Ge Zhang[1]，Chunyang Wang[2*]，Bin Liu[1]

[1] School of Optoelectronic Engineering, Xi'an University of Technology, Shaanxi, Xi'an, 710000;

[2] Xi'an University of Technology, Xi'an Key Laboratory of Active Optoelectronic Imaging Detection Technology, Shaanxi, Xi'an, 710021;

**Abstract** Advances in deep learning have led to the development of numerous point cloud networks for visual analysis. However, the sparsity and irregularity of point clouds leave considerable room for further improvement in network performance. To enhance the feature extraction and representation capabilities of point cloud networks, we propose Geometry-Guided Dual-Domain Grouped Feature Enhancement (GDGFE). In the spatial domain, each channel group aggregates neighboring patch features based on inter-patch geometric relationships and within-group feature differences. In the channel domain, GDGFE combines local geometric information with global context to dynamically adjust cross-group interaction weights within each patch. Finally, weighted residual connections fuse the feature updates from both domains. In ablation experiments on PointMamba, incorporating GDGFE adds 0.526 million parameters and improves overall accuracy from 93.6% to 94.8% on ModelNet40 and from 89.31% to 90.35% on the PB_T50_RS split of ScanObjectNN. On S3DIS Area 5, GDGFE improves mean intersection over union (mIoU) across all four semantic segmentation backbones, with gains ranging from 1.1 to 1.7 percentage points.

## 1 Introduction

The widespread adoption of affordable and effective 3D sensors [1], [2] in autonomous driving, robotics, and augmented reality has made point cloud processing increasingly important in academic research, defense, and industry. Whereas 2D images are defined on a regular pixel grid, real-world point clouds typically represent object surfaces as sparse, irregularly distributed samples in 3D space. This sampling pattern complicates common visual perception tasks such as object classification and segmentation.

Early approaches to 3D vision used convolutional neural networks to extract features from multiple 2D views of an object or scene [3], [4]. Point-based networks such as PointNet and PointNet++ subsequently learned features directly from 3D point sets [5]–[7]. PointNet++ captured local geometry at multiple scales through hierarchical sampling and neighborhood aggregation. Other studies improved downstream performance by changing either the training samples or the way neighboring features are aggregated. PointAugment [8] learns sample-specific geometric transformations during training, improving the accuracy of point cloud classifiers [9], [10]. For semantic segmentation, CGA [11] predicts whether each neighbor belongs to the same class as the central point and uses this prediction to guide feature aggregation in segmentation networks [12], [13]. Point features support classification, semantic segmentation, and 3D object detection, although each task uses them differently. Classification networks pool point features into an object-level representation for category prediction [8], [14]. Semantic segmentation networks apply a shared prediction head to assign a semantic label to each point [12], [15]. In 3D object detection, VoteNet [16] uses seed point features to predict offsets toward object centers and aggregates the resulting votes to generate 3D bounding box proposals. To enhance intermediate features across these tasks, Qiu et al. (2023) introduced PnP-3D, which combines local geometric and feature information with a global bilinear response. Under sparse sampling or partial occlusion, the geometric cues available for feature learning can vary across patches of the same object. Attention mechanisms weight features according to their learned affinities [17]. The geometry observed around each patch provides an additional cue for determining which neighboring patches and feature channels should contribute to its representation. We therefore introduce Geometry-Guided Dual-Domain Grouped Feature Enhancement (GDGFE), a module that can be integrated into backbone layers that provide patch center coordinates and their corresponding features. In the spatial domain, each channel group aggregates features from neighboring patches based on relative offsets between patch centers and within-group feature differences. In the channel domain, local geometric statistics guide cross-group interaction within each patch.

In sparse, irregularly sampled point clouds, spatial feature aggregation captures local shape by combining information from neighboring points according to their relative positions, while channel modeling modulates the encoder’s response to different feature patterns. Grouped vector attention learns a separate set of weights over neighboring points for each channel group [18]. Another approach enhances point cloud features by combining local geometric context with a global bilinear response [19]. Even within a single object, different patches may retain different cues for classification. For example, a well-sampled patch may reveal the local surface shape, whereas a sparsely sampled patch at an edge may preserve only a fragment of the contour. Global pooling yields a single object-level channel descriptor shared by all patches. On its own, this descriptor offers limited guidance on how to combine features from different channel groups at a given location. Using the geometry observed in each patch’s neighborhood to guide cross-group interaction within that patch could therefore help the network make better use of locally available discriminative cues.

We therefore propose Geometry-Guided Dual-Domain Grouped Feature Enhancement

(GDGFE), a method for joint spatial–channel feature enhancement in point clouds through geometry-guided cross-group interaction. Given patch center coordinates and the corresponding patch features, GDGFE aggregates features from neighboring patches separately within each channel group. At each patch, it combines neighborhood geometry, the features of individual channel groups, and global context to dynamically regulate information exchange among those groups. The module returns an enhanced feature vector at each input location with the same number of channels as the input. It can therefore be integrated into network layers that provide spatial coordinates and their corresponding features.

Our main contributions are threefold.

1. We propose GDGFE, a module for joint spatial–channel feature enhancement that can be integrated into point cloud backbones. The module uses local geometry to guide spatial feature aggregation across neighboring patches. Within each patch, it uses both shared object-level context and the geometry observed in that patch’s neighborhood to regulate information exchange among channel groups. Residual fusion incorporates the local spatial update and the cross-group feature update into the original representation of each patch.

2. We design two complementary operations, grouped spatial aggregation and geometry-guided dynamic cross-group interaction. In the spatial domain, we partition the feature channels of each patch into groups. Each group learns its own weights for aggregating features from neighboring patches based on normalized relative offsets between patch centers, the corresponding distances, and within-group feature differences. In the channel domain, global average and max pooling across patches provide object-level context for recalibrating channel responses. For each patch, we then combine local geometric statistics with pairwise correlations between its channel-group features to construct a cross-group interaction matrix. Each entry specifies the relative contribution of a given source group to a given receiving group.

3. We show that GDGFE improves overall accuracy for point cloud classification and mean intersection over union for semantic segmentation across multiple backbones. In ablation studies on PointMamba, predicting a cross-group interaction matrix for each patch yields higher classification accuracy than sharing a single matrix across patches. Even when local geometry already guides spatial aggregation, adding a geometric bias to the cross-group scores further improves overall accuracy by 0.2 percentage points on ModelNet40 and 0.34 percentage points on ScanObjectNN.

# 2 Related Work

## 2.1 Spatial and Channel Feature Enhancement in 2D Convolutional Networks

Conventional convolutional neural networks share kernel weights across locations on a regular pixel grid. As receptive fields expand with depth, successive layers combine local edge and texture cues into representations of shape. ResNet [20] uses shortcut connections to add a block’s input to the residual learned by its convolutional branch, providing a direct path for feature propagation through the network. Squeeze-and-excitation (SE) blocks [21] adapt intermediate features to image content by applying global average pooling to each channel. The resulting descriptor is used to predict channel-wise scaling factors that emphasize the most discriminative responses for the input image. The Convolutional Block Attention Module (CBAM) [22] combines channel selection with spatial weighting. It first estimates channel weights using average and max pooling over the spatial dimensions. It then pools the reweighted features across channels and applies a 2D convolution to generate a spatial attention map. All pixel locations in an image share the same channel weights, while the spatial weights can vary by location. In an image, the sampling grid fixes the relative positions of pixels within each convolutional window. In an irregularly sampled point cloud, neighborhoods and the geometric relationships within them must be determined from the coordinates of the observed points.

## 2.2 Modeling Spatial Neighborhoods and Context in Point Clouds

PointNet [5] encodes each point using a shared multilayer perceptron and applies max pooling to obtain an object-level representation that is invariant to point order. This symmetric pooling operation retains the maximum response in each channel, while local shape also depends on the relative arrangement of neighboring points. PointNet++ [6] builds a hierarchy of neighborhoods around sampled centers and combines local features across scales to accommodate variations in sampling density. DGCNN [9] constructs each edge feature from the central point’s feature vector and the feature offset from that point to its neighbor. It recomputes the nearest-neighbor graph in feature space at each layer, allowing spatially distant points with similar features to become neighbors.

Attention and sequence modeling offer additional ways to aggregate information across points. Point Transformer [22] incorporates relative positional encodings into both the computation of local attention weights and the transformation of value vectors. In Point Transformer V2 [18], channels in the same group share a set of aggregation weights over neighboring points. PointMamba [23] orders local point patches using a Hilbert curve and its transposed variant, then propagates context across patches through a state-space encoder. Mamba3D [24] combines local norm pooling with bidirectional state-space modeling. Its forward branch propagates information along the patch sequence, while its backward branch models dependencies across feature channels.

When the number of Euclidean nearest neighbors is fixed, a decrease in sampling density can increase the spatial extent of a neighborhood. Occlusion on one side can also leave the observed neighbors concentrated on the visible side of the center point. Two neighborhoods with the same number of points may therefore retain different cues about contour orientation and how the local surface extends through each neighborhood. To handle partial observations, EPiC [25] combines classification predictions from point subsets obtained through random sampling, local patch sampling, and curve-based sampling. Nguyen et al. [26] generate partial point clouds from multiple viewpoints and pair each with an image from the corresponding viewpoint and a text description of the object. They use these examples during pretraining to learn object representations under partial visibility.

## 2.3 Point Clouds Point Cloud Feature Enhancement

Local geometry can guide both neighborhood construction and the identification of discriminative structures. GDANet [27] uses graph filter responses in local neighborhoods to extract components with high and low geometric variation, corresponding to contours and smooth surfaces, respectively. It then uses complementary attention to integrate each component into the original point features. Point-MixSim [28] uses an energy function to reweight salient points and relates their responses to global features.

For joint spatial–channel modeling, DTNet [29] computes self-attention across points and across channels in parallel, then fuses the features from the two branches. PnP-3D [19] first aggregates coordinate and feature information within local neighborhoods. It then constructs a global bilinear response from the outer product of per-point and per-channel descriptors. The authors demonstrate the effectiveness of this mechanism in point cloud classification, semantic segmentation, and 3D object detection. For LiDAR-based detection, UniMamba [31] partitions voxel features along the channel dimension and routes the resulting groups to local and global sequence encoders, allowing different channel groups to aggregate information over different spatial ranges.

Existing methods use local geometry to determine how much each neighboring point contributes to the central point’s representation [18]. They also combine per-point and per-channel statistics to enhance feature responses [19]. In these approaches, local geometry primarily guides neighborhood aggregation. Few explicitly model how the geometry observed around a patch should regulate information exchange among channel groups within that patch. We therefore propose GDGFE, which couples grouped spatial aggregation with geometry-guided cross-group interaction for joint spatial–channel feature enhancement.

# 3 Method

Figure 1 illustrates the architecture of GDGFE. For each object, the module takes as input the coordinates of N patch centers, $P \in \mathbb{R}^{N \times 3}$, and the corresponding patch embeddings, $F \in \mathbb{R}^{N \times C}$, where C denotes the number of feature channels. Geometric edge descriptors derived from the patch center coordinates guide grouped spatial aggregation, yielding the spatially enhanced features $U$. The module uses object-level context extracted from $U$ to recalibrate channel responses. Together with the geometric statistics of each patch’s neighborhood, this context also modulates interactions among channel groups within that patch. At each patch location, the module fuses the projected output of cross-group interaction with the spatial update and the original patch features, yielding an $N \times C$ matrix of enhanced patch features. In the PointMamba backbone, GDGFE operates after patch embedding and before the patches are ordered along space-filling curves. The backbone forms two sequences by applying the Hilbert and Trans-Hilbert orderings to both the enhanced patch features and the positional embeddings derived from the patch center coordinates. Each sequence passes through its corresponding order indicator. The backbone then concatenates the two sequences and feeds the result into the Mamba encoder. The classification head maps the pooled encoder output to class scores.

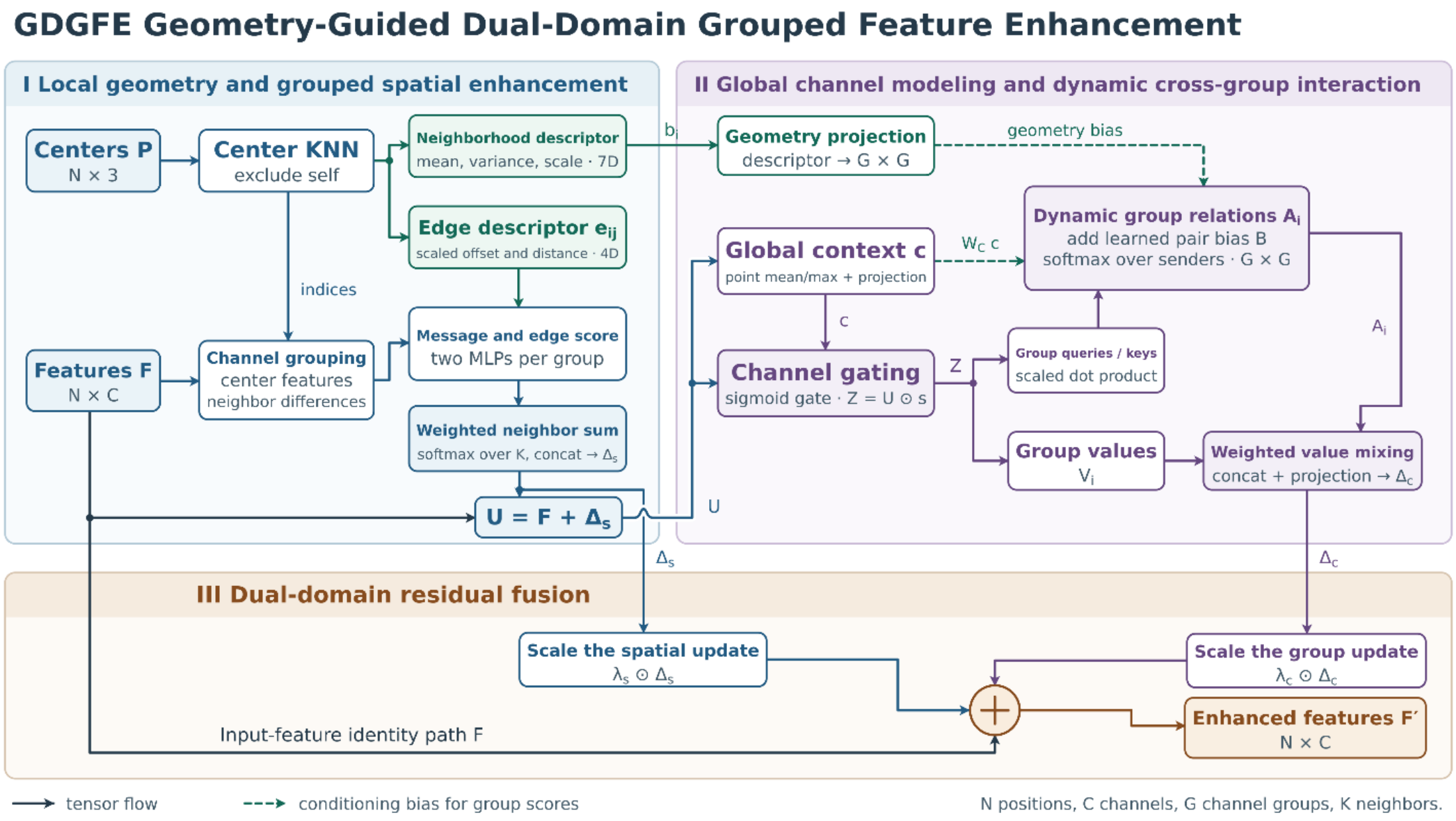

Fig. 1. Architecture of the GDGFE module. (1) Grouped spatial aggregation. The patch center coordinates $P$ define the $K$-nearest-neighbor neighborhoods. Each channel group aggregates neighboring patch features using weights derived from relative offsets between patch centers, the corresponding distances, and within-group feature differences. Concatenating the group outputs yields the spatial update $\Delta_s$. (2) Geometry-guided dynamic cross-group interaction. Global average and max pooling across the spatially enhanced patch features $U = F + \Delta_s$ provide the global context $c$ for channel recalibration. For each patch $i$, local geometric statistics and $c$ modulate the similarity scores between channel groups. The resulting matrix $A_i$ weights the contribution of each source group to each receiving group within that patch, yielding the cross-group update $\Delta_c$. (3) Dual-domain residual fusion. The two updates are scaled and added to the input features to produce $F' = F + \lambda_s \odot \Delta_s + \lambda_c \odot \Delta_c$. Solid arrows indicate tensor flow, and dashed green arrows indicate the geometric and contextual biases added to the group similarity scores.

Point clouds represent the geometry of object surfaces through discrete 3D samples with a sparse, irregular spatial distribution. Because these samples have no predefined connectivity, local geometry must be inferred from the relative positions and spatial distribution of a limited number of neighboring points. Even with a fixed number of neighbors, the spatial extent of a neighborhood and the angular distribution of its points can vary across locations. To exploit these local geometric cues, we propose Geometry-Guided Dual-Domain Grouped Feature Enhancement (GDGFE), which jointly enhances point cloud features in the spatial and channel domains. In the spatial domain, each channel group aggregates features from neighboring patches using weights derived from relative offsets between patch centers and within-group feature differences. In the channel domain, GDGFE combines local geometric descriptors, the current patch’s channel-group features, and global context to dynamically regulate information exchange among channel groups within that patch.

## 3.1 Local Geometric Descriptors and Grouped Spatial Feature Enhancement

Each patch embedding aggregates information from the raw points within its patch. To characterize the geometric relationships between neighboring patches, we treat the $N \geq 2$ patch centers of a given object as nodes. For each center i, we identify its nearest neighbors by Euclidean distance in 3D and denote their index set by $\mathcal{N}_i$. The search excludes i itself and selects the eight nearest centers by default, or all remaining centers if fewer than eight are available. Thus, the embedding layer constructs patches from raw points, and the enhancement module constructs neighborhoods among patch centers.

For each neighbor $j \in \mathcal{N}_i$, the displacement from center i to neighbor j is $\Delta P_{ij} = P_j - P_i$. We compute the local scale $r_i$ by averaging the squared Euclidean norms of these displacements over the neighborhood, adding $\varepsilon^2$, and taking the square root. Here, $\varepsilon > 0$ is a constant used for numerical stability. For each coordinate, we compute the mean and population variance of the normalized displacements $\Delta P_{ij} / r_i$ across neighbors, yielding the vectors $\mu_i$ and $\nu_i$, respectively. The following equations define the edge descriptor $e_{ij}$ and the neighborhood descriptor $b_i$ for center i, respectively.

$$e_{ij} = \left[ \frac{\Delta P_{ij}}{r_i} \middle\| \frac{\| \Delta P_{ij} \|_2}{r_i} \right], b_i = \left[ \mu_i \middle\| \nu_i \middle\| \frac{r_i}{r_0} \right] \tag{1}$$

In Eq. (1), $\|$ denotes concatenation, and $r_0$ is a positive reference scale expressed in the same units as the input coordinates. We set $r_0 = 1$ in our configuration. The four-dimensional edge descriptor $e_{ij}$ encodes the normalized displacement and distance from center *i* to neighbor *j*. We use this descriptor to estimate the edge weight and construct the feature message passed along that edge. The seven-dimensional neighborhood descriptor $b_i$ summarizes the spatial distribution of the neighboring patch centers. The mean vector $\mu_i$ gives the direction and magnitude of the offset of their centroid from center i in normalized coordinates. The three components of $\nu_i$ quantify the spread along each coordinate axis, and the ratio $r_i / r_0$ retains information about the neighborhood’s spatial extent before normalization. Thus, neighborhoods with similar normalized shapes but different spatial extents can provide distinct geometric cues for subsequent cross-group interaction.

Drawing on relative position modeling in point clouds [10] and grouped neighborhood attention [4], we divide the C channels of each patch feature vector $f_i$ into G groups of equal width $d = C / G$. For group g, we construct the message from neighbor j to center i by combining their within-group feature difference with the edge descriptor $e_{ij}$. The resulting grouped spatial update is given by

$$u_i^{(g)} = f_i^{(g)} + \sum_{j \in \mathcal{N}_i} a_{ij}^{(g)} \phi_g \left( \left[ f_j^{(g)} - f_i^{(g)} \Vert e_{ij} \right] \right) \tag{2}$$

In Eq. (2), $\phi_g$ denotes the message function for channel group g. A separate scoring network assigns a score to each edge $(i, j)$ using the group feature at the central patch, $f_i^{(g)}$, the within-group feature difference $f_j^{(g)} - f_i^{(g)}$, and the edge descriptor $e_{ij}$. Applying softmax over the neighbors $j \in \mathcal{N}_i$ yields the edge weight $a_{ij}^{(g)}$, which all d channels in group g share for that edge.

All groups use the same neighborhood indices and edge geometry. Each group learns its own message and scoring functions, implemented as separate two-layer perceptrons with ReLU activation. Within each group, the parameters of both functions are shared across all patches and neighborhood edges. The same edge can therefore contribute different updates to different channel groups. We concatenate the group outputs in their original channel order to obtain $u_i$, preserving its correspondence with the patch center $P_i$. We then use the resulting patch features to estimate the object-level context and the location-dependent cross-group interaction weights.

## 3.2 Global Channel Modeling and Geometry-Guided Estimation of Cross-Group Relations

A local neighborhood captures only part of an object. To draw on information from other visible parts of the same object when combining local features, we apply global average pooling and global max pooling to the spatially enhanced features $U$ along the patch dimension. For each channel, average pooling captures its mean response across patches, while max pooling retains its strongest response over the visible parts of the object [16]. We concatenate the two pooled vectors and apply a linear projection followed by a ReLU activation to obtain a compact object-level context vector $c$. With $C = 384$ channels and a channel reduction ratio of 4, the concatenated vector has $2C = 768$ components, and $c$ has $C / 4 = 96$ components.

The context vector $c$ serves two functions. First, following the channel recalibration approach in [15], we apply a linear projection followed by a sigmoid activation to produce a $C$-dimensional channel weight vector $s$. All patches of the same object share $s$. Elementwise multiplication of each patch feature vector $u_i$ by these weights yields the recalibrated features $z_i = u_i \odot s$. Second, we map $c$ to a score bias for each pair of channel groups. These biases allow object-level statistics to modulate the relative weights that each receiving group assigns to information from different source groups.

To allow cross-group relations to vary across patch locations, we partition the recalibrated feature vector $z_i$ using the original channel grouping. Within-group linear projections map the features of receiving group g to a query vector $q_i^{(g)}$ and those of source group h to a key vector $k_i^{(h)}$. A linear projection followed by a ReLU activation maps the seven-dimensional neighborhood descriptor $b_i$ to a geometric embedding $t_i$. At patch i, the interaction score for information transfer from group h to group g is given by

$$l_{i,g,h} = \frac{\left(q_i^{(g)}\right)^{\top} k_i^{(h)}}{\sqrt{d}} + [W_G t_i]_{g,h} + [W_C c]_{g,h} + b_{g,h}^{A} \tag{3}$$

The scaled dot product in Eq. (3) measures the feature affinity between the two groups at patch i. The matrices $W_G$ and $W_C$ project the local geometric embedding and the object-level context, respectively, each producing $G^2$ scores. Each score vector is reshaped into a $G \times G$ matrix, and $[\cdot]_{g,h}$ denotes the entry in row g and column h. The learnable bias $b_{g,h}^{A}$ is specific to the group pair and shared across samples and patch locations. For each receiving group g, applying softmax over the source groups h yields row g of the cross-group interaction matrix $A_i \in \mathbb{R}^{G \times G}$.

For a fixed receiving group, softmax is invariant to adding the same geometric bias to every source-group score. We therefore estimate a separate geometric bias for each ordered pair of channel groups. For example, when neighbors shift from an approximately symmetric distribution around the patch center to a concentration on one side, their mean normalized displacement shifts toward that side. The geometric projection can translate this shift into a change in the relative scores of the source groups, allowing patches that share the same object-level context to assign different cross-group interaction weights.

## 3.3 Dynamic Cross-Group Feature Transfer and Dual-Domain Residual Fusion

Each row of the cross-group interaction matrix $A_i$ corresponds to a receiving group, and each column corresponds to a source group. With $C = 384$ channels and $G = 4$ groups, each patch has a $4 \times 4$ interaction matrix. Each source group projects its recalibrated features into a 96-dimensional value vector. At patch i, receiving group g aggregates the four value vectors using the weights in row g of $A_i$, yielding

$$\nu_i^{(g)} = \sum_{h=1}^{G} A_{i,g,h} W_V^{(h)} z_i^{(h)} \tag{4}$$

Here, $W_V^{(h)}$ is the value projection matrix for source group h. The diagonal entry in each row weights the receiving group’s own projected features, while the off-diagonal entries weight the projected features from other groups. The weighted sum in Eq. (2) runs over neighboring patches indexed by j. In Eq. (4), the patch i is fixed, and the sum runs over source groups h. The neighborhood descriptor $b_i$ and the spatially enhanced feature vector $u_i$ link these two operations, allowing features aggregated from neighboring patches to be recombined according to the local geometry at patch i.

We concatenate the outputs of the receiving groups in group order to form $\nu_i$ and project this vector back into the input channel space using the output projection matrix $W_o$. We then add the local spatial update and the cross-group interaction update to the original patch embedding $f_i$ as two separate residual terms to obtain the enhanced feature vector

$$f_i = f_i + \lambda_s \odot \left( u_i - f_i \right) + \lambda_c \odot \left( W_o \nu_i \right) \tag{5}$$

In Eq. (5), $\odot$ denotes elementwise multiplication, and $\lambda_s$ and $\boldsymbol{\lambda}_c$ are learnable C-dimensional scaling vectors. Because $u_i$ already includes the central patch feature $f_i$, the difference $u_i - f_i$ isolates the contribution from neighboring patches. The channel branch uses the full spatially enhanced features to compute the object-level context and the patch-specific group features. The projected term $W_o \nu_i$ returns the recombined responses to patch i. Thus, $\lambda_s$ controls the magnitude of the direct spatial update, while spatial information also influences the cross-group update through channel recalibration and the cross-group interaction weights.

Both residual scaling vectors are shared across samples and patches. We initialize every component to $10^{-3}$ so that the module initially makes only small adjustments to the original representations. When both scaling vectors are zero, the module implements the identity mapping, with $f_i = f_i$ for every patch.

# 4 Experiment

We conduct extensive experiments with multiple baseline networks and benchmark datasets to evaluate the effectiveness of GDGFE in point cloud classification and semantic segmentation. The following subsections describe the experimental setup for each task.

## 4.1 Point Cloud Classification

Classification baselines. We use DGCNN [9], Point-MAE [33], PointMamba [24], and Point-JEPA [34] as classification baselines. DGCNN dynamically constructs a nearest-neighbor graph in the feature space of each layer. Its EdgeConv blocks aggregate edge features that encode differences between a central point and its neighbors, yielding per-point representations. Point-MAE and Point-JEPA both use Transformer encoders to represent local point patches, but their pretraining objectives differ. Point-MAE reconstructs the 3D coordinates of points in masked patches from the visible patches, whereas Point-JEPA predicts the latent representations of target patches from context patches. PointMamba orders patches along a Hilbert curve and its transposed variant, then uses a state-space encoder to propagate context along the resulting sequences. These baselines span dynamic graph convolution, patch-level self-attention, and state-space modeling. They also allow us to examine how GDGFE performs with backbones trained under different pretraining objectives.

Classification datasets. ModelNet40 [35] is a synthetic benchmark comprising 12311 CAD models from 40 object categories. The corresponding point clouds are obtained by uniformly sampling the surface of each mesh. The official split contains 9843 training samples and 2468 test samples. ScanObjectNN [36] contains 14298 object point clouds derived from scans of real-world environments, with 11,416 samples for training and 2882 for testing. Following [37], we use PB_T50_RS, the most challenging perturbed variant of ScanObjectNN.

Experimental setup. For controlled comparisons, we sample 1,024 points per object and use only their 3D coordinates as input. In DGCNN, we insert GDGFE immediately after neighborhood max pooling in each EdgeConv block. At each insertion point, GDGFE takes the input point coordinates and the corresponding per-point features from that block. In each of the other three backbones, we insert a single GDGFE module after local patch embedding and use the patch center coordinates to guide feature enhancement. Point-MAE concatenates the enhanced patch embeddings with the classification token and feeds the resulting sequence into the Transformer encoder. PointMamba orders the enhanced patch embeddings along its space-filling curves before passing them to the state-space encoder. Point-JEPA passes the enhanced patch embeddings to the context encoder used for downstream classification.

Classification results. Table 1 compares the overall accuracy (OA) of the four classification backbones with and without GDGFE on ModelNet40 and the PB_T50_RS variant of ScanObjectNN. Using only the 3D coordinates of 1,024 points per object, the GDGFE-enhanced models improve classification accuracy over their respective baselines. The gains are observed across backbones based on dynamic graph convolution, patch-level self-attention, and state-space modeling.

Table 1 Overall classification results (%) on ModelNet40 and ScanObjectNN. OA denotes overall accuracy.

| Method | ModelNet40 | PB_T50_RS |
| --- | --- | --- |
| | OA(%) | OA(%) |
| DGCNN | 92.9 | 78.10 |
| Point-MAE | 93.8 | 85.18 |
| PointMamba | 93.6 | 89.31 |
| Point-JEPA | 94.1 | 86.60 |
| DGCNN+ GDGFE | 94.4 | 79.85 |
| Point-MAE+ GDGFE | 94.3 | 86.40 |
| PointMamba+ GDGFE | - | - |
| Point-JEPA+ GDGFE | 95.3 | 88.57 |

## 4.2 Point Cloud Semantic Segmentation

Semantic Segmentation Baselines. We adopt PointNet++ [6], PointNeXt-B [37], Point Transformer V3 [38], and PointMamba [24] as baseline networks. PointNet++ extracts local geometric features through hierarchical set abstraction and progressively propagates features back to the original points via distance-weighted interpolation and skip connections. PointNeXt-B introduces inverted residual bottlenecks into this hierarchical architecture, decoupling feature transformations within local neighborhoods from pointwise channel transformations after aggregation. Point Transformer V3 orders points along space-filling curves, partitions consecutive points into patches, and computes self-attention within each patch. Cross-patch information exchange is achieved by varying the serialization order. PointMamba employs a consistent traverse serialization strategy to organize point sequences according to different coordinate axis priorities and propagates contextual information along these sequences using selective state space models. By comparing the mean intersection over union (mIoU) of each backbone with and without GDGFE, we investigate the effect of the proposed module on pointwise semantic prediction across three types of architectures, namely hierarchical neighborhood aggregation, patch-based self-attention, and state space modeling.

Semantic Segmentation Dataset. S3DIS [44] comprises high-resolution 3D scans of 272 rooms across six large indoor areas, covering various room types, including offices, storage rooms, and conference rooms. Specifically, each room contains between 0.5 and 2.5 million points, each annotated with one of 13 semantic categories. Following the standard Area 5 evaluation protocol, we use Area 5 for testing and the remaining five areas for training. For a fair comparison, per-point RGB values are used as additional input features for all models.

Experimental Setup. Following the classification experiments in Section 4.1, we evaluate each semantic segmentation backbone with and without GDGFE. All experiments follow the Area 5 split of S3DIS, with Area 5 used for testing and the remaining five areas for training. For all four backbones, a single GDGFE module is inserted at the end of the penultimate encoder stage. For single-scale PointNet++, the module is placed immediately after the set abstraction (SA) layer at this stage. For PointNeXt-B, it is inserted after the last inverted residual block (InvResMLP) of the corresponding stage. For Point Transformer V3 and PointMamba, GDGFE is applied to the outputs of the last serialized attention block and the last Mamba block at this stage, respectively. GDGFE takes the 3D coordinates and their corresponding point features at the current resolution as inputs, constructs spatial neighborhoods within each sample, and exploits neighborhood geometry to regulate information transfer across channel groups. The enhanced features are subsequently fed into the next encoder stage and incorporated into feature fusion at the corresponding decoder resolution through skip connections. For each backbone, we use the same data preprocessing, backbone initialization, training strategy, and testing protocol for the original model and its GDGFE-enhanced counterpart. We report mean per-class accuracy (mAcc) and mean intersection over union (mIoU).

Semantic segmentation results. As shown in Table 2, incorporating GDGFE improves the mean accuracy (mAcc) of the four backbone networks, PointNet++, PointNeXt-B, Point Transformer V3, and PointMamba, on the S3DIS validation set by 2.6, 1.3, 0.9, and 2.3 percentage points, respectively. Their mean intersection over union (mIoU) also increases by 1.7, 1.6, 1.1, and 1.4 percentage points, respectively. These results demonstrate that GDGFE consistently improves semantic segmentation performance across backbone networks with different architectures, validating the effectiveness of the proposed method and its adaptability to diverse backbones. Among all evaluated configurations, Point Transformer V3 + GDGFE achieves the highest mAcc and mIoU, reaching 79.8% and 74.5%, respectively. This further demonstrates the capability of the proposed method to enhance the point cloud feature representations learned by backbone networks.

Table 2 Point cloud semantic segmentation results on the S3DIS validation set.

| Method | S3DIS | |
| --- | --- | --- |
| | mAcc(%) | mIoU(%) |
| PointNet++ | 67.1 | 53.5 |
| PointNeXt-B | 73.7 | 67.3 |
| Point Transformer V3 | 78.9 | 73.4 |
| PointMamba | 68.2 | 58.4 |
| PointNet+++ GDGFE | 69.7 | 55.2 |
| PointNeXt-B + GDGFE | 75.0 | 68.9 |
| Point Transformer V3 + GDGFE | 79.8 | 74.5 |
| PointMamba+ GDGFE | 70.5 | 59.8 |

## 4.3 Ablation experiment

To investigate the effects of grouped spatial enhancement, dynamic cross-group interaction, and geometric bias on point cloud classification, ablation experiments are conducted using PointMamba as the backbone on ModelNet40 and the PB_T50_RS split of ScanObjectNN, with 1024 and 2048 input points, respectively. All configurations use the same pretrained PointMamba weights to initialize the backbone and are fine-tuned end-to-end on their respective training sets. The four enhancement configurations are integrated after point-patch embedding and before spatial serialization. For each dataset, all experiments follow the same data augmentation strategy, number of training epochs, and evaluation protocol. The overall accuracy (OA) and the number of additional parameters relative to the original backbone are reported.

Table 3 Structural Ablation Results of GDGFE on PointMamba and Corresponding Additional Parameter Counts.

| Method | Δ Parameters (M) | ModelNet40<br>OA（%） | PB_T50_RS<br>OA（%） |
| --- | --- | --- | --- |
| Original PointMamba | 0.000 | 93.6 | 89.31 |
| Grouped Spatial Enhancement Only | 0.152 | 93.9 | 89.49 |
| Static Cross-Group Interaction | 0.448 | 94.3 | 89.66 |
| Dynamic Cross-Group Interaction<br>(Without Geometric Bias) | 0.524 | 94.6 | 90.01 |
| GDGFE | 0.526 | 94.8 | 90.35 |

As shown in Table 3, the full GDGFE module achieves the highest overall accuracy (OA) among the configurations evaluated in both classification experiments. With 0.526 million additional parameters, GDGFE raises PointMamba’s OA from 93.6% to 94.8% on ModelNet40 and from 89.31% to 90.35% on the PB_T50_RS split of ScanObjectNN, corresponding to gains of 1.2 and 1.04 percentage points, respectively.

With grouped spatial enhancement alone, each channel group independently weights and aggregates features from neighboring patches based on their positions and feature differences relative to the center patch. This configuration improves OA over the original PointMamba by 0.3 percentage points on ModelNet40 and 0.18 percentage points on PB_T50_RS. The next configuration adds global channel gating and introduces static cross-group interaction through a learnable weight matrix shared across all samples and patches. Together, these two changes yield further gains of 0.4 and 0.17 percentage points, respectively.

We then retain grouped spatial enhancement and global channel gating while replacing the shared static matrix with a dynamic weight matrix computed for each patch. Each patch uses its own channel-group features and the object-level context to determine the relative contributions of the sending groups to each receiving group. Even without a geometric bias, dynamic cross-group interaction improves OA over its static counterpart by 0.3 percentage points on ModelNet40 and 0.35 percentage points on PB_T50_RS.

Both the dynamic variant without geometric bias and the full GDGFE module use relative coordinates and distances for spatial aggregation. The full module also uses local geometry directly to compute the cross-group weights. Specifically, it maps the per-axis means and variances of the normalized relative coordinates, together with the neighborhood scale, to an additive bias for each cross-group interaction score. Adding this bias requires only 2,304 additional parameters and yields further OA gains of 0.2 percentage points on ModelNet40 and 0.34 percentage points on PB_T50_RS. On PB_T50_RS, the gain from the geometric bias is close to the 0.35-percentage-point gain from replacing static interaction with dynamic interaction. These results indicate that explicitly incorporating neighborhood geometry into cross-group interaction can improve classification accuracy even when spatial aggregation already uses the geometric relationships between patches.

# 5 Conclusion

We propose GDGFE, a module that jointly enhances spatial and channel features in point cloud backbones. In the spatial domain, GDGFE learns neighborhood aggregation weights separately for each channel group using the coordinate offsets and within-group feature differences between each neighbor and the center point. In the channel domain, it uses global context to recalibrate channel responses and incorporates the directional bias, dispersion, and spatial extent of each neighborhood when computing cross-group weights. Even when two patches share the same object-level context, the relative contributions of the sending groups to each receiving group can therefore vary with the local structure visible in each patch. GDGFE scales the feature updates from spatial aggregation and cross-group interaction with learnable residual weights and adds them to the original features. Each output feature remains aligned with its corresponding input location, allowing the module to be integrated into both point-level and patch-level backbones.

# Declaration of competing interest

The authors declare that they have no known competing financial interests or personal relationships that could have appeared to influence the work reported in this paper.